\documentclass[10pt,twocolumn,letterpaper]{article}

\usepackage{wacv}  % camera-ready (official WACV 2027 kit); review version was [review,datasets]
\usepackage[T1]{fontenc}
\usepackage{algorithm}
\usepackage{algorithmic}
\usepackage{multirow}
\usepackage{booktabs}
\usepackage{amsmath}
\usepackage{graphicx}
\definecolor{wacvblue}{rgb}{0.21,0.49,0.74}
\usepackage[pagebackref,breaklinks,colorlinks,allcolors=wacvblue]{hyperref}
\hypersetup{pdftitle={CaliDoc: Calibrated Field-Level Risk and Annotation Auditing for Document Information Extraction},pdfauthor={Mohammed Hamdan and Mohamed Cheriet}}

\newcommand{\methodname}{CaliDoc}
\newcommand{\suppurl}{https://github.com/MHHamdan/CaliDoc/releases/download/wacv2027-camera-ready/CaliDoc_WACV2027_Supplementary.pdf}
\newcommand{\suppsec}[1]{\href{\suppurl}{Supplementary Sec.~#1}}

\newcommand{\baseSroieMsRiskFld}{0.099}
\newcommand{\baseSroieMsRiskFldSd}{0.002}
\newcommand{\baseSroieMsRiskTok}{1.000}

\newcommand{\cleanNEligible}{16}

\newcommand{\cordCovGapClustered}{45.9}
\newcommand{\cordCovGapFld}{33.3}
\newcommand{\cordCovGapInterp}{32.2}
\newcommand{\cordCovGapMarg}{45.8}
\newcommand{\cordCovGapMond}{16.4}
\newcommand{\cordCovGapTok}{42.3}
\newcommand{\cordCrcInterpCovGapMid}{18.4}

\newcommand{\cordCrcInterpRiskMid}{0.035}
\newcommand{\cordCrcInterpSizeMid}{1.12}
\newcommand{\cordECE}{1.27}
\newcommand{\cordECESd}{0.22}
\newcommand{\cordEceSeed}{1.57}
\newcommand{\cordEmptyCorrect}{68.2}
\newcommand{\cordEmptyRate}{9.9}
\newcommand{\cordF}{95.15}
\newcommand{\cordFSd}{1.23}
\newcommand{\cordFSeedList}{93.44/95.70/96.29}
\newcommand{\cordFSpread}{2.85}
\newcommand{\cordFeasBound}{8}

\newcommand{\cordLacCovNinety}{87.5}

\newcommand{\cordLacCovSeed}{87.9}
\newcommand{\cordLacSizeNinety}{0.89}

\newcommand{\cordLacSpread}{0.85}

\newcommand{\cordMcCov}{78.6}
\newcommand{\cordMcEce}{2.77}
\newcommand{\cordMcPasses}{20}
\newcommand{\cordMzeroCovRange}{1.7}
\newcommand{\cordNBelowFeas}{24}
\newcommand{\cordNClasses}{44}

\newcommand{\cordNEligible}{11}

\newcommand{\cordNPresent}{22}

\newcommand{\cordNZeroClasses}{19}

\newcommand{\cordOpMulti}{100.0}
\newcommand{\cordOpPninety}{3}

\newcommand{\cordRiskFld}{0.108}

\newcommand{\cordSizeFld}{2.92}
\newcommand{\cordSizeMarg}{0.90}
\newcommand{\cordSizeMond}{2.49}
\newcommand{\cordSizeMult}{3.2}

\newcommand{\cordSizeRateHOLM}{0.000}

\newcommand{\cordSizeTok}{0.90}

\newcommand{\crossConfMaxDelta}{0.20}

\newcommand{\funsdAnswerF}{0.829}

\newcommand{\funsdECE}{6.37}
\newcommand{\funsdECESd}{0.76}
\newcommand{\funsdF}{82.39}
\newcommand{\funsdFSd}{0.65}
\newcommand{\funsdHeaderF}{0.559}
\newcommand{\funsdHeaderSup}{119}
\newcommand{\funsdLacCovNinety}{94.5}

\newcommand{\funsdLacSizeNinety}{1.74}

\newcommand{\funsdNEligible}{3}

\newcommand{\funsdNPresent}{3}

\newcommand{\funsdQuestHolm}{0.1086}
\newcommand{\funsdQuestNCorrFifty}{20}

\newcommand{\funsdQuestP}{0.0362}
\newcommand{\funsdQuestPowerFifty}{0.93}
\newcommand{\funsdQuestPowerFive}{0.73}

\newcommand{\funsdQuestPowerTwo}{0.53}
\newcommand{\funsdQuestionF}{0.854}

\newcommand{\funsdSizePct}{+23}

\newcommand{\funsdSizeRateHOLM}{0.025}
\newcommand{\funsdSizeRateUncorr}{0.140}

\newcommand{\leAumAuprcHi}{0.859}
\newcommand{\leAumAuprcLo}{0.117}
\newcommand{\leBaseRankHi}{46}
\newcommand{\leBaseRankLo}{21}
\newcommand{\leCleanlabAuprcHi}{0.951}
\newcommand{\leCleanlabAuprcLo}{0.047}
\newcommand{\leNClasses}{54}
\newcommand{\leOursAuprcHi}{0.169}
\newcommand{\leOursAuprcLo}{0.007}

\newcommand{\leOursRankBioShift}{38}
\newcommand{\leOursRankHi}{12}
\newcommand{\leOursRankLo}{6}
\newcommand{\leOursRankUniform}{48}
\newcommand{\maskFamilyTotal}{36}

\newcommand{\matchedNCovs}{0.810/0.910/0.954/0.922/0.905}

\newcommand{\mzero}{25}
\newcommand{\nBoot}{5,000}
\newcommand{\nCorruptSeeds}{30}
\newcommand{\noiseCovClean}{96.4}
\newcommand{\noiseCovDirty}{73.9}

\newcommand{\noiseFlipped}{40}

\newcommand{\noiseTotalTokens}{19,367}
\newcommand{\nullReps}{200}
\newcommand{\otherMzeroCovRange}{0.3}
\newcommand{\pooledAddrBY}{0.0072}
\newcommand{\pooledAddrHolm}{0.0040}
\newcommand{\pooledNEligible}{20}

\newcommand{\robustFunsdFDrop}{0.56}

\newcommand{\robustWorstCovDrop}{1.53}

\newcommand{\sroieAddrCIhi}{4.91}
\newcommand{\sroieAddrCIlo}{3.37}
\newcommand{\sroieAddrEnr}{4.07}
\newcommand{\sroieAddrHolm}{0.0008}

\newcommand{\sroieAggMaxTrueRisk}{0.114}

\newcommand{\sroieAggMeanTrueCov}{0.762}
\newcommand{\sroieAggMeanTrueRisk}{0.238}

\newcommand{\sroieAlignNoncontigPct}{0.10}
\newcommand{\sroieAlignNumericCum}{97.38}

\newcommand{\sroieAlignNumericPct}{0.13}

\newcommand{\sroieAlignPunctPct}{2.80}

\newcommand{\sroieAlignStrictPct}{94.45}

\newcommand{\sroieAlignUnmatchedPct}{2.52}
\newcommand{\sroieBAddrCovRep}{0.444}
\newcommand{\sroieBAddrCovStd}{0.000}

\newcommand{\sroieCompCIhi}{1.94}
\newcommand{\sroieCompCIlo}{1.66}
\newcommand{\sroieCompEnr}{1.80}
\newcommand{\sroieCompHolm}{0.0008}

\newcommand{\sroieCovGapFld}{2.1}
\newcommand{\sroieCovGapMarg}{71.1}
\newcommand{\sroieCovGapMond}{3.4}
\newcommand{\sroieCovGapTok}{90.0}

\newcommand{\sroieF}{94.54}
\newcommand{\sroieFSd}{0.33}

\newcommand{\sroieFTCovTen}{0.897}

\newcommand{\sroieFTFullSpanTen}{0.856}

\newcommand{\sroieFieldAddressStrict}{85.6}
\newcommand{\sroieFieldCompanyStrict}{95.1}

\newcommand{\sroieFieldTotalStrict}{99.1}

\newcommand{\sroieGateTestPct}{94.02}

\newcommand{\sroieGateTrainPct}{94.68}

\newcommand{\sroieIAddrCovMarg}{95.9}
\newcommand{\sroieIAddrCovRep}{0.261}
\newcommand{\sroieIAddrCovStd}{0.959}

\newcommand{\sroieLenPninety}{12}

\newcommand{\sroieMondCovMax}{100.0}
\newcommand{\sroieMondCovMin}{87.0}
\newcommand{\sroieNClasses}{9}
\newcommand{\sroieNEligible}{4}
\newcommand{\sroieNEvSpans}{420}

\newcommand{\sroieNZeroClasses}{6}
\newcommand{\sroieOCovMarg}{96.1}
\newcommand{\sroieOShare}{84}

\newcommand{\sroieOpSingleton}{99.0}

\newcommand{\sroieQhatMarg}{0.0056}
\newcommand{\sroieQhatMax}{0.9996}
\newcommand{\sroieQhatMin}{0.0027}
\newcommand{\sroieQhatRatio}{367}
\newcommand{\sroieRiskFld}{0.091}
\newcommand{\sroieRiskTok}{1.000}

\newcommand{\sroieSizeMond}{0.90}

\newcommand{\sroieSizePct}{+10}

\newcommand{\sroieSpanCovFld}{0.909}

\newcommand{\sroieSpanCovTok}{0.000}
\newcommand{\sroieSpansPerDoc}{4}
\newcommand{\sroieSpearmanLenScore}{0.59}

\newcommand{\sroieTokenCov}{89.8}
\newcommand{\sroieTokenCovFrac}{0.898}

\newcommand{\sroierepAddrCIhi}{1.10}
\newcommand{\sroierepAddrCIlo}{0.41}
\newcommand{\sroierepAddrEnr}{0.79}

\newcommand{\sroierepAddrP}{0.8666}
\newcommand{\sroierepCovGapMarg}{52.7}

\newcommand{\sroierepairedSpanCovFld}{0.894}

\newcommand{\sroierepairedSpanCovTok}{0.257}

\newcommand{\startShiftPowerMax}{0.20}

\newcommand{\wildrecPowerMax}{0.00}

\newcommand{\wildreceiptECE}{1.81}
\newcommand{\wildreceiptECESd}{0.08}
\newcommand{\wildreceiptF}{94.38}
\newcommand{\wildreceiptFSd}{0.27}
\newcommand{\wildreceiptFTCovSdTwo}{0.002}
\newcommand{\wildreceiptFTCovTwo}{0.980}
\newcommand{\wildreceiptFTFullSpanTwo}{0.979}
\newcommand{\wildreceiptFTSingleTwo}{88.8}
\newcommand{\wildreceiptFTSizeTwo}{1.16}
\newcommand{\wildreceiptLacCovNinety}{89.8}

\newcommand{\wildreceiptLacSizeNinety}{0.93}

\newcommand{\wildreceiptLenMax}{2}

\newcommand{\wildreceiptNEligible}{2}

\newcommand{\wildreceiptNPresent}{22}

\newcommand{\wildreceiptOpEmpty}{6.3}

\newcommand{\wildreceiptOpSingleton}{92.9}

\newcommand{\wildreceiptSizeRateHOLM}{0.000}

\newcommand{\wildreceiptSpearmanLenScore}{0.04}

\def\wacvPaperID{1597}
\def\confName{WACV}
\def\confYear{2027}

\begin{document}

\title{\methodname{}: Calibrated Field-Level Risk and Annotation Auditing for Document Information Extraction}

\author{
Mohammed Hamdan \qquad Mohamed Cheriet\\
Synchromedia Laboratory, \'Ecole de Technologie Sup\'erieure (\'ETS), Montr\'eal, QC, Canada
}

\maketitle

%------------------------------------------------------------------------
\begin{abstract}
Conformal prediction for document information extraction is typically evaluated at the token or representative-token level. We show that such proxy-level guarantees can hide failures at the level of complete fields consumed by downstream applications: on SROIE, a LayoutLMv3-Large tagger achieves nominal token coverage at a 90\% target, yet not a single complete field span is fully covered, because marginal calibration is dominated by the majority background class. We introduce \methodname{}, a calibration-and-audit framework that makes the complete field---not the token---the unit of reliability. Treating documents as exchangeable units, \methodname{} applies conformal risk control to max-token span scores at the complete-field level, bounding the expected fraction of missed fields per document. Without retraining the extractor, it improves full-span coverage and reduces span-level CovGap, at a prediction-set cost that varies across datasets. The same calibration doubles as an annotation audit: a boundary-escape test---with a conditional-randomization null, Holm familywise-error control, and document-blocked bootstrap corroboration---asks whether field escapes concentrate near boundaries, localizes annotation defects, and confirms their repair through independent re-alignment. Controlled corruption experiments characterize its detection behavior and its blind spot on short fields.
\end{abstract}

%------------------------------------------------------------------------
\section{Introduction}
\label{sec:intro}

Document information extraction runs in workflows where a confident error can propagate into financial, medical, or administrative decisions. Conformal prediction (CP) provides finite-sample coverage control under exchangeability~\cite{vovk2005algorithmic, angelopoulos2021gentle}; in document key information extraction (KIE), Rombach and Mehdiyev~\cite{rombach2026beyond} score the first token of each entity and report marginal coverage over entity instances.

The key issue is the \emph{unit of reliability}. A practitioner consumes a complete field, not an isolated or representative token, and marginal coverage of either proxy does not guarantee that every token in the delivered BIO (Begin--Inside--Outside) span is covered. On SROIE, our tagger reaches $\sroieTokenCov\%$ token coverage at a $90\%$ target while none of the $\sroieNEvSpans$ gold field spans is fully covered: the threshold is sized for the \texttt{O} class ($\sroieOShare\%$ of tokens), and \sroieNZeroClasses{} of \sroieNClasses{} label classes receive $0\%$ coverage. This can happen whenever a high-support class dominates marginal calibration while complete fields need several coordinated token decisions.

We change the measured object rather than retrain the extractor: the document is the exchangeable unit, the risk is the per-document fraction of missed fields, and conformal risk control on a max-token span score bounds its expectation. The same calibrated threshold also audits whether escapes concentrate at field boundaries, where alignment and BIO annotation errors often appear.

We make three contributions. \textbf{First}, we show that token-level conformal guarantees can coexist with failures of complete-field reliability, motivating evaluation at the delivered field level (Section~\ref{sec:perclass_entity}). \textbf{Second}, we instantiate conformal risk control at the complete-field level using a max-token span score, which turns complete-field reliability into a scalar risk-control problem without retraining the extractor (Sections~\ref{sec:spancrc} and~\ref{sec:spancrc_results}). \textbf{Third}, we derive from the same calibrated threshold a boundary-escape audit combining conditional randomization, Holm multiplicity control, and document-blocked corroboration to localize annotation issues and validate repairs (Sections~\ref{sec:boundary_escape} and~\ref{sec:sroie_repair}).

%------------------------------------------------------------------------
\section{Related Work}
\label{sec:related}

Layout-aware encoders jointly model text, position and image~\cite{xu2020layoutlm, xu2021layoutlmv2, huang2022layoutlmv3}, with OCR-free~\cite{kim2022donut, lee2023pix2struct} and graph-based~\cite{luo2023docgraphlm} alternatives. We take the backbone as given: our contribution is what is measured and calibrated on top of it.

\subsection{Uncertainty Quantification}

Temperature scaling~\cite{guo2017calibration} and Monte-Carlo (MC) Dropout~\cite{gal2016dropout} improve confidence estimates but guarantee no coverage; conformal prediction~\cite{vovk2005algorithmic} does, containing the true label with probability at least $1-\alpha$ given an exchangeable calibration set (see Campos et al.~\cite{campos2024conformal} for a survey in natural language processing).

RAPS~\cite{angelopoulos2021raps} regularizes adaptive prediction sets (APS) toward smaller sets; Mondrian (class-conditional) CP~\cite{vovk2005algorithmic} thresholds each class separately so majority classes cannot dominate. It is data-hungry: Ding et al.~\cite{ding2023clustered} show it becomes infeasible with many classes and few points each and propose \emph{clustered} CP, while Ding et al.~\cite{ding2025longtailed} interpolate between marginal and class-conditional thresholds for long-tailed labels. We evaluate both (Section~\ref{sec:conditional_baselines}) against the feasibility bound $n \geq \lceil (1-\alpha)/\alpha \rceil - 1$, summarized by CovGap~\cite{ding2023clustered}, the mean absolute deviation of class-conditional coverage from the target. Group-conditional CP goes further---simultaneous covariate-shift guarantees~\cite{gibbs2025conditional}, overlapping label-dependent groups~\cite{bairaktari2025kandinsky}---the principled extension if field type were crossed with span length or document subtype; our field-conditional thresholds keep to disjoint groups. Conformal risk control (CRC)~\cite{angelopoulos2024crc} generalizes coverage to any monotone bounded loss; this is what lets us control field-miss risk rather than token coverage, and it enables the shift from proxy-level coverage to field-miss risk used here. Fisch et al.~\cite{fisch2022conformal} control the expected number of false positives in multi-label prediction sets---risk control over a different set-valued loss; neither their construction nor standard token CP yields a guarantee on complete BIO spans, which our max-token score obtains as a scalar problem. Also relevant: cross-conformal prediction~\cite{vovk2015cross}, and temperature scaling weakening coverage when fit on the calibration set~\cite{dabah2024tempcp}.

\subsection{Conformal Prediction for Document Information Extraction}
\label{sec:rw_cp_doc}

The closest prior work is Rombach and Mehdiyev~\cite{rombach2026beyond}, who apply split conformal prediction to key information extraction on WildReceipt across four layout-aware backbones, scoring each semantic entity by the negated logit at its \emph{first} token with a marginal guarantee over entity instances. Conformal prediction has thus already been brought to document KIE; what we change is the object that is guaranteed. Their guarantee is stated at the representative-token level, whereas we target the complete field as the delivered unit consumed by document extraction workflows, which lets us control the expected fraction of missed fields at the document level directly. Section~\ref{sec:spancrc} makes the complete field and document-level field-miss risk the guaranteed objects, scoring each span by its worst token so full-span coverage becomes a scalar conformal problem; their calibration uses one fixed 100-receipt split, ours is document-disjoint over three splits with $K{=}5$ cross-conformal validation on CORD. They flag per-field over- and under-coverage without class-conditional calibration as future work; field-conditional risk control is one answer, compared at their operating point in Section~\ref{sec:alpha002}.

Structured conformal prediction takes the opposite route, certifying a \emph{set of candidate structures}: conformalized beam search returns sets of decoded sequences~\cite{deutschmann2024conformalbeam}, conformal language modeling calibrates sampling and filtering over full generations~\cite{quach2024clm}, and Singer et al.~\cite{singer2026nercp} build sets of entire sentence labelings for named entity recognition (NER). All require access to decoding or sampling. \methodname{} leaves the classifier and its argmax decoding fixed: SpanCRC enumerates no BIO sequences, and the output stays a single extraction with certified per-field miss risk---simpler to deploy, conservative on long fields through the max score (Section~\ref{sec:spancrc}).

\subsection{Label-Noise Detection and Dataset Auditing}
\label{sec:rw_label_noise}

Confident learning~\cite{northcutt2021confident} estimates the joint distribution of noisy and true labels, and Northcutt et al.~\cite{northcutt2021pervasive} document pervasive test-set errors; Wang et al.~\cite{wang2022tokenerrors} extend this to \emph{token classification}---the closest detector to ours, benchmarked in Section~\ref{sec:audit_baselines} with area-under-the-margin (AUM)~\cite{pleiss2020aum} and cartography~\cite{swayamdipta2020cartography}. Within CP, Zhan et al.~\cite{zhan2025cleaning} discard suspect instances by inductive-CP $p$-values, and Einbinder et al.~\cite{einbinder2024labelnoise} and Sesia et al.~\cite{sesia2024noisy} characterize how contamination shifts coverage. That noise perturbs coverage is known; we add a diagnostic with an explicit null, which raw per-class rates cannot supply.

Zhang et al.\ have questioned these benchmarks directly, re-annotating FUNSD and CORD at word level~\cite{zhang2023readingorder} and showing that FUNSD's block-level annotation couples segment and entity labels spuriously~\cite{zhang2024deficiencies}---independent evidence that the defects we surface are real. RoDLA~\cite{chen2024rodla} benchmarks layout analysis under perturbation and OHRBench~\cite{ohrbench2025} traces OCR-error cascades; we report coverage, not only accuracy, under perturbation.

%------------------------------------------------------------------------
\section{Method}
\label{sec:method}

\subsection{Setup and Conformal Prediction}

Given a document image and its OCR token stream, we predict a BIO tag per token and a prediction set $\mathcal{C}(x)$ satisfying $P(y \in \mathcal{C}(x)) \geq 1-\alpha$; the backbone is LayoutLMv3-Large~\cite{huang2022layoutlmv3} under a token-classification head. Given a calibration set $\{(x_i, y_i)\}_{i=1}^n$ and a nonconformity score $s(x, y)$, conformal prediction constructs $\mathcal{C}(x) = \{y : s(x, y) \leq \hat{q}\}$ with $\hat{q}$ the $(1-\alpha)(1 + 1/n)$-quantile of calibration scores.

We implement two conformal methods: \textbf{LAC}~\cite{sadinle2019least} (least-ambiguous set-valued classifier), with nonconformity score $s_{\text{LAC}}(x, y) = 1 - p(y \mid x)$, and \textbf{APS}~\cite{romano2020classification}, whose score $s_{\text{APS}}(x, y) = \sum_{y': p(y'|x) \geq p(y|x)} p(y'|x)$ includes labels in decreasing probability order until the cumulative probability passes the threshold.

Post-hoc temperature scaling~\cite{guo2017calibration} precedes score computation, with $T$ fitted by negative log-likelihood on the early-stopping split---disjoint from calibration and evaluation, since fitting $T$ on the calibration set weakens the guarantee~\cite{dabah2024tempcp}; fitted values are in \suppsec{S1}.

\subsection{Token-Level Coverage and Why It Is the Wrong Unit}

Applied to NER, both scores yield independent per-token prediction sets with coverage marginal over tokens. A practitioner consumes \emph{fields}: a field is recovered only if every token of its span is correct, so token coverage $1-\alpha$ implies nothing about span coverage---the two can be \sroieTokenCovFrac{} and \sroieSpanCovTok{} on the same data (Section~\ref{sec:perclass_entity})---and token sets need not even be BIO-consistent.

\subsection{Span-Level Conformal Risk Control}
\label{sec:spancrc}

Let a gold span be a maximal BIO segment $s=(a,b,t)$ of field type $t$. Define its nonconformity score as the largest token score inside it,
\begin{equation}
S(s) = \max_{a \le i < b}\, \bigl(1 - p(g_i \mid x_i)\bigr),
\label{eq:span_score}
\end{equation}
where $g_i$ is the gold tag. The construction is deliberate: span $s$ is fully covered at threshold $\lambda$ \emph{iff} $S(s) \le \lambda$, so span coverage is a one-dimensional conformal problem---no sequence search, constrained decoding or retraining. The maximum is forced by this event rather than selected among alternatives: any score whose sub-level sets equal the full-coverage event at every $\lambda$ coincides with $S(s)$. A mean or a within-span quantile certifies a \emph{different} event---bounded average token error, or coverage of some fraction of tokens---not a tighter version of full-span coverage. The price is conservatism that grows with span length, since the maximum of $L$ scores is stochastically nondecreasing in $L$; field-conditional calibration absorbs the between-field part of that growth, length being largely field-determined.

Spans within a page are not exchangeable---one misaligned OCR line corrupts several---so split CP over spans is not licensed; the exchangeable unit is the \emph{document}, and we control a risk~\cite{angelopoulos2024crc}. For calibration document $j$ with span set $\mathcal{S}_j \neq \emptyset$, let
\begin{equation}
R_j(\lambda) = \frac{1}{|\mathcal{S}_j|}\sum_{s \in \mathcal{S}_j} \mathbf{1}\bigl[S(s) > \lambda\bigr]
\end{equation}
be the fraction of its fields missed at $\lambda$. Each $R_j$ is non-increasing and right-continuous in $\lambda$, bounded in $[0,1]$, with $R_j(1)=0$. Setting $\hat{R}(\lambda)=\frac{1}{n}\sum_j R_j(\lambda)$ and
\begin{equation}
\hat{\lambda} = \inf\Bigl\{\lambda : \tfrac{n\hat{R}(\lambda)+1}{n+1} \le \alpha \Bigr\}
\label{eq:crc}
\end{equation}
yields the finite-sample, distribution-free guarantee $\mathbb{E}\bigl[R_{n+1}(\hat{\lambda})\bigr] \le \alpha$: on a fresh document containing at least one gold field, the expected fraction of gold fields missed is at most $\alpha$. Throughout, we reserve \emph{expected field-miss risk} for this formally controlled quantity and \emph{full-span coverage} for the empirical fraction of gold spans all of whose tokens are covered; the theorem bounds the former, not the latter.

\textbf{Field-conditional thresholds.} Applying Eq.~\ref{eq:crc} per field type $t$, over calibration documents containing a type-$t$ span, gives $\hat{\lambda}_t$ controlling the type-$t$ risk on fresh documents containing that type. Prediction sets use a \emph{candidate-label} rule: token $i$'s set is $\{y : 1 - p(y \mid x_i) \le \hat{\lambda}_{\mathrm{type}(y)}\}$, with non-field labels on the pooled $\hat{\lambda}$. Under this rule a gold type-$t$ span is fully covered \emph{iff} $S(s) \le \hat{\lambda}_t$: the calibrated and deployed rules coincide, and no threshold selection depends on test-time predictions. Field types with fewer than $m_0=25$ calibration spans fall back to the pooled $\hat{\lambda}$, mirroring the null-cluster device of clustered CP~\cite{ding2023clustered}---without it, low-support fields get $\hat{\lambda}_t=1$ and the set degenerates to the full label space (the $m_0$ sweep is descriptive only; Section~\ref{sec:spancrc_results}). Two caveats: fallback types inherit only the pooled document-level bound, and aggregate full-span coverage under the mixed rule is empirical---the formal statements are the pooled bound and the per-type bounds for supported types.

\subsection{The Boundary-Escape Test}
\label{sec:boundary_escape}

The same threshold supports a diagnostic. At reference threshold $\tau=\hat{\lambda}$ (the pooled value from Eq.~\ref{eq:crc}, so no free parameter is introduced), the \emph{escape set} of span $s$ is $E(s)=\{i \in [a,b) : 1-p(g_i \mid x_i) > \tau\}$, with $k_s=|E(s)|$ and length $L_s=b-a$. A span is \emph{informative} iff $0 < k_s < L_s$; if nothing escapes or everything escapes, the positions carry no information. Writing $\mathcal{B}_s$ for the two edge positions $\{a, b-1\}$, the field statistic is
\begin{equation}
W_t = \sum_{s \in \mathcal{I}_t} \bigl| E(s) \cap \mathcal{B}_s \bigr|.
\end{equation}

The test is a conditional randomization test, and we state its null exactly. Conditional on the observed $(L_s,k_s)$ of \emph{every} informative type-$t$ span, $H_0^t$ asserts that each span's escaped-position set is uniform over the $\binom{L_s}{k_s}$ position subsets, jointly independently across spans; the edge count of one span is then $\mathrm{Hypergeometric}(L_s,|\mathcal{B}_s|,k_s)$ and $W_t$ is their sum. We evaluate this product randomization null by $B=\nBoot$ Monte-Carlo draws, reporting $p_t = (1+\#\{b: W_t^{(b)} \ge W_t\})/(B+1)$. Nothing here is edge-specific: any position subset fixed independently of the escape locations yields the same conditional null with $|\mathcal{B}_s|$ substituted; testing several masks enlarges the Holm family to every (field, mask) pair, and post-hoc masks are invalid (\suppsec{S5}).

Cross-span independence is an \emph{assumption}, not a consequence, and is in tension with our own exchangeability model: spans in one document can share a defect, which is why Section~\ref{sec:spancrc} takes the document as the exchangeable unit. We therefore pair every $p$-value with a \emph{document-blocked} cluster bootstrap of the enrichment ratio, resampling whole documents so independence is assumed only across documents, and claim a finding only when the two agree.

Two dependence questions arise and stay separate. \textbf{(A) Across field hypotheses}, Holm~\cite{holm1979} controls familywise error under arbitrary dependence \emph{between} valid $p$-values, so no model of how fields covary is needed; Benjamini--Hochberg (BH)~\cite{benjamini1995fdr} and Benjamini--Yekutieli (BY)~\cite{benjamini2001dependency} are reported alongside. \textbf{(B) Validity of each raw $p_t$} rests entirely on the product randomization null---cross-span assumption included---which no multiplicity procedure repairs; the document-blocked bootstrap corroborates under arbitrary \emph{within}-document dependence but does not restore that validity. Raw $p$, adjusted values, $B$, seed, and bootstrap intervals are in \suppsec{S5}. A field type is \emph{eligible} only if it contributes an informative span; ineligible types are untested, never clean. Spans of length $\le 2$ are a structural blind spot: every position is an edge, shifting $W_t$ and its null identically. Both $\tau$ and eligibility are invariant under the randomization (proofs in \suppsec{S5}).

The null is \emph{support-adaptive} (few informative spans give a wide null and no rejection---the failure mode of comparing raw quantiles across classes with $8$ and $2{,}400$ calibration points) and \emph{difficulty-adaptive} (a uniformly hard field escapes everywhere, enrichment $1.0$). Each rejection reports $W_t/\mathbb{E}[W_t]$ and the modal argmax label over escaped tokens: a directed repair hypothesis rather than an unlocalized alarm.

%------------------------------------------------------------------------
\section{Experiments}
\label{sec:experiments}

\subsection{Datasets}

\textbf{FUNSD}~\cite{jaume2019funsd}: 199 scanned forms, 7 BIO labels, $134/15/50$. \textbf{CORD}~\cite{park2019cord}: 1{,}000 receipts, $800/100/100$; deriving the schema from the data yields 29 fields / 54 BIO labels, where the widely reused hardcoded 61-label list silently corrupts ${\sim}5\%$ of tokens (Section~\ref{sec:cp_data_audit_discussion}). \textbf{WildReceipt}~\cite{sun2021wildreceipt}: 1{,}739 receipts, $1{,}167/100/472$, 49 BIO labels on OCR boxes (no string alignment needed). \textbf{SROIE}~\cite{huang2019sroie} enters only as a case study (Section~\ref{sec:sroie_repair}).

\subsection{Implementation Details}

All four datasets fine-tune LayoutLMv3-Large with AdamW and best-checkpoint selection on a held-out early-stopping split; full hyperparameters, hardware, determinism settings, and split definitions are in \suppsec{S1}. Headline metrics average over training seeds $\{42,123,456\}$; ablations use the seed-42 checkpoint, and conformal coverage is additionally averaged over three calibration splits. Multi-seed reporting matters: single-seed CORD F1 spans $\cordFSpread$ points ($\cordFSeedList$) purely through early stopping firing at different epochs on a 50-document split, while LAC coverage at the $90\%$ target moves $\cordLacSpread$.

Conformal splits are document-level and disjoint by construction: CORD calibrates on a dedicated 50-document split separate from its early-stopping split, with a runtime guard making calibration documents unreachable during training; FUNSD and WildReceipt use document-level 70/30 calibration/evaluation splits of the test set ($35/15$ and $330/142$ documents)---valid split conformal, since no test document influenced training, early stopping, temperature, or model selection (calibrating on \emph{training} documents would bias scores optimistically). Labels are word-level: each word is scored by its first subword with continuations masked, so the conformal unit is the word, $L_s$ counts words, and subword expansion never enters Eq.~\ref{eq:span_score} (\suppsec{S1}).

\subsection{Main Results}

The backbone is competent but not the contribution: over three training seeds, entity F1 is $\cordF \pm \cordFSd$ (CORD, full 54-label schema), $\funsdF \pm \funsdFSd$ (FUNSD), $\wildreceiptF \pm \wildreceiptFSd$ (WildReceipt) and $\sroieF \pm \sroieFSd$ (SROIE). Published FUNSD/CORD numbers rest on \emph{segment-level} layout positions (every word of a segment shares one 2D box, leaking the boundaries the task asks for---``not directly comparable'' to word-level work in LayoutLMv3's own terms), so our word-level scores sit at or above the word-level range and we claim no gap to the segment-level state of the art (full comparison and caveats in \suppsec{S2}). FUNSD additionally pays a protocol cost: 15 of 149 training documents are held out for early stopping and temperature.

FUNSD's weakest class is \texttt{HEADER} (F1 $\funsdHeaderF$ at $\funsdHeaderSup$ supporting tokens, versus $\funsdAnswerF$ (\texttt{ANSWER}) and $\funsdQuestionF$ (\texttt{QUESTION})), a combination of limited support and visual similarity to surrounding text; the full per-class breakdown is in \suppsec{S2}.

\subsection{Conformal Prediction Results}

At the $90\%$ target, token-level LAC coverage / average set size is $\cordLacCovNinety/\cordLacSizeNinety$ on CORD, $\funsdLacCovNinety/\funsdLacSizeNinety$ on FUNSD and $\wildreceiptLacCovNinety/\wildreceiptLacSizeNinety$ on WildReceipt (full LAC/APS grids in \suppsec{S3}); CORD's gap survives $K{=}5$ cross-conformal validation~\cite{vovk2015cross} to within $\crossConfMaxDelta$ points, so it is a genuine calibration-to-test shift, not data reuse. More important for what follows, small average sizes hide empty sets: CORD's $\cordLacSizeNinety$ is below one because the LAC threshold falls under the top-1 probability for confident tokens---$\cordEmptyRate\%$ of tokens receive an \emph{empty} set, of which $\cordEmptyCorrect\%$ would have been classified correctly.

\subsubsection{At the Operating Point of the Closest Prior Work}
\label{sec:alpha002}

Rombach and Mehdiyev~\cite{rombach2026beyond} report WildReceipt at $\alpha=0.02$: $98.3\%$ coverage over entity instances, set size $1.38$, $70\%$ singletons. The same construction on our probabilities gives $\wildreceiptFTCovTwo \pm \wildreceiptFTCovSdTwo$ coverage, size \wildreceiptFTSizeTwo, $\wildreceiptFTSingleTwo\%$ singletons---stated, not ranked, since backbone, score, schema and calibration split all differ. The instructive part is what each unit certifies: full-span coverage at the same threshold is \wildreceiptFTFullSpanTwo{} here, while on SROIE at $\alpha=0.10$ the first-token unit attains \sroieFTCovTen{} against \sroieFTFullSpanTen{} full-span, and token-marginal calibration gives the catastrophic version (\sroieSpanCovTok). The proxy-to-field distance is a dataset- and operating-point-dependent accident neither construction measures---why the delivered object should carry the guarantee.

\subsubsection{Per-Class Coverage as a Data Audit}
\label{sec:perclass_entity}

Per-class coverage exposed a label-schema bug in our own CORD pipeline (Section~\ref{sec:cp_data_audit_discussion}) and, independently, the annotation noise in SROIE's standard release; under the corrected CORD schema (\cordNClasses{} classes, no background class) the \texttt{O} anomaly disappears by construction.

Table~\ref{tab:mondrian_sroie} shows the diagnostic firing on SROIE. Under a \emph{single marginal threshold} ($\hat{q}=\sroieQhatMarg$), coverage is $\sroieTokenCov\%$ overall---indistinguishable from the $90\%$ target---yet \sroieNZeroClasses{} of \sroieNClasses{} label classes, including all four field-initial \texttt{B-} classes, are covered $0\%$ of the time; only \texttt{O} ($\sroieOShare\%$ of tokens, $\sroieOCovMarg\%$) and \texttt{I-ADDRESS} ($\sroieIAddrCovMarg\%$) clear the target, because the threshold is sized for them. At the level a practitioner consumes, across $\sroieNEvSpans$ gold entity spans \emph{not one} is fully covered (\sroieSpanCovTok{} span against \sroieTokenCovFrac{} token coverage).

Class-conditional (Mondrian) calibration \emph{repairs} this, and cheaply: every class returns to $\sroieMondCovMin$--$\sroieMondCovMax\%$ at average set size \sroieSizeMond, CovGap falling $\sroieCovGapMarg \to \sroieCovGapMond$ percentage points (pp). The audit signal is the \emph{price} Mondrian pays: per-class quantiles spanning a factor of $\sroieQhatRatio$, from \sroieQhatMin{} (\texttt{O}) to \sroieQhatMax{} (\texttt{I-TOTAL}). Some of that spread is thin support---why a raw spread is a screening signal, not evidence, and why Section~\ref{sec:boundary_escape} replaces it with a statistic that has a null. Among the four equally-supported \texttt{B-} classes, \texttt{B-ADDRESS} demands the largest quantile, and an independent re-alignment of the official Task-3 strings (Section~\ref{sec:sroie_repair}) implicates \texttt{address} as well: two unrelated instruments, one field.

\begin{table}[t]
\centering
\includegraphics[width=0.86\linewidth]{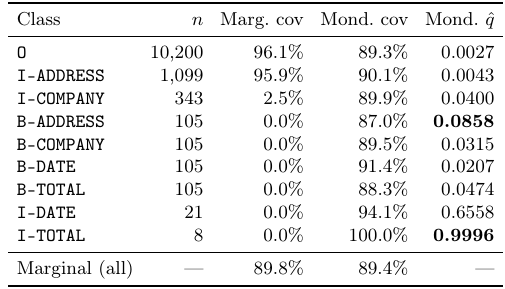}
\caption{SROIE, LAC at the 90\% target, mean over 3 calibration splits.
\textbf{Marg.\ cov}: per-class coverage under the single marginal threshold.
\textbf{Mond.}: class-conditional calibration, repairing per-class coverage
by spending quantiles spanning a factor of \sroieQhatRatio.}
\label{tab:mondrian_sroie}
\end{table}

\begin{figure*}[t]
\centering
\includegraphics[width=0.88\linewidth]{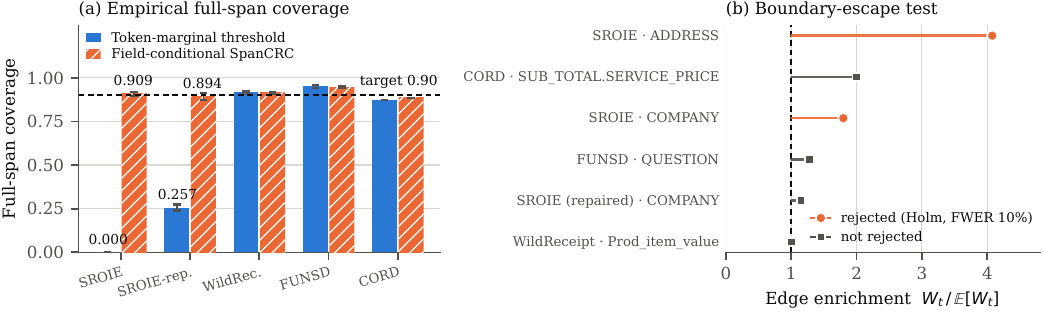}
\caption{\textbf{(a)} \emph{Empirical} full-span coverage at the $90\%$ target, mean $\pm$ s.d.\ over calibration splits---not the formal guarantee, which bounds expected field-miss risk (Table~\ref{tab:spancrc}). Under the token-marginal threshold \emph{none} of SROIE's $\sroieNEvSpans$ gold spans is covered despite $\sroieTokenCov\%$ token coverage; field-conditional SpanCRC (the mixed rule of Section~\ref{sec:spancrc}: per-type thresholds where supported, pooled fallback otherwise) returns it to \sroieSpanCovFld{} and leaves already-working datasets essentially unchanged. \textbf{(b)} Boundary-escape edge enrichment $W_t/\mathbb{E}[W_t]$ for every rejected field and each dataset's most enriched field (\suppsec{S5}). At familywise level $0.10$ the test rejects \texttt{ADDRESS} and \texttt{COMPANY} on SROIE and no eligible field elsewhere, repaired SROIE included.}
\label{fig:spancrc_main}
\end{figure*}

\subsection{Restoring Span Coverage}
\label{sec:spancrc_results}

Table~\ref{tab:spancrc} and Figure~\ref{fig:spancrc_main}(a) apply Section~\ref{sec:spancrc} to the same probabilities; set sizes use the deployable candidate-label rule, and the formally controlled quantity is the first pair of columns. On SROIE the token-marginal threshold leaves realized field-miss risk \sroieRiskTok---\emph{every} gold field missed on every document---which field-conditional risk control brings to \sroieRiskFld{} against the $\alpha=0.10$ bound on its expectation; empirically, full-span coverage \sroieSpanCovTok $\to$ \sroieSpanCovFld{} and span CovGap $\sroieCovGapTok \to \sroieCovGapFld$ pp at a $\sroieSizePct\%$ set-size increase. WildReceipt is essentially free; FUNSD pays $\funsdSizePct\%$ for a modest gain. CORD is our weakest case: most field types sit below the $m_0=\mzero$ fallback, so we buy only $\cordCovGapTok \to \cordCovGapFld$ pp while set size inflates $\cordSizeMult\times$ ($\cordSizeTok \to \cordSizeFld$), rare fields' large $\hat\lambda_t$ admitting their labels into most tokens' sets; its realized risk \cordRiskFld{} sits just above $\alpha$ on its single calibration split, consistent with a bound on the expectation over calibration draws. Sweeping $m_0 \in \{10,15,25,50\}$ (descriptive, not a tuning run) moves span coverage by at most $\cordMzeroCovRange$ pp on CORD and $\otherMzeroCovRange$ pp elsewhere (\suppsec{S4}). The method helps in proportion to how badly the marginal threshold fails, and needs per-field spans to do so.

Length stratification confirms the mechanism (\suppsec{S4}): length and span score correlate at Spearman $\sroieSpearmanLenScore$ on SROIE (p90 span length $\sroieLenPninety$) against $\wildreceiptSpearmanLenScore$ on WildReceipt (spans $\le \wildreceiptLenMax$). Calibrating the pooled threshold on alternative span scores lands each near \emph{its own} event while abandoning the delivered one: on SROIE the mean-score rule gives $\sroieAggMeanTrueCov$ true full-span coverage and $\sroieAggMeanTrueRisk$ realized document risk, against $\sroieAggMaxTrueRisk$ under the max. CORD's set-size cost has a repair that keeps a guarantee: fixing a per-field threshold \emph{shape}~\cite{ding2025longtailed} on half the calibration documents and choosing the interpolation \emph{level} by CRC on the other half retains the finite-sample pooled document-level bound (Proposition~3, \suppsec{S4}) while removing the set-size cost---realized risk \cordCrcInterpRiskMid{} at $\alpha=0.10$, span CovGap $\cordCovGapFld \to \cordCrcInterpCovGapMid$ pp at set size \cordCrcInterpSizeMid{} instead of \cordSizeFld, no empty sets. Its price is conservatism where calibration documents are few (FUNSD); a \emph{field-conditional} guarantee is not provided.

None of this is specific to the backbone scale or the calibration protocol. LayoutLMv3-\textsc{Base} under the identical protocol reproduces the SROIE collapse on all three training seeds---near-nominal token coverage, \emph{zero} fully covered spans, risk $\baseSroieMsRiskTok$ repaired to $\baseSroieMsRiskFld \pm \baseSroieMsRiskFldSd$, the audit rejecting only \texttt{ADDRESS} and \texttt{COMPANY} every time---and matches the clean-benchmark pattern; retraining WildReceipt over three seeds with calibration carved from its \emph{training} partition, official test untouched, changes neither F1 nor any conclusion (\suppsec{S2}).

\begin{table}[t]
\centering
\includegraphics[width=0.88\linewidth]{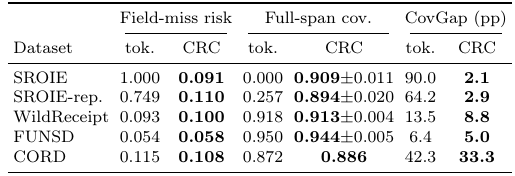}
\caption{Token-marginal threshold versus field-conditional SpanCRC at the
$90\%$ target, mean over calibration splits. \textbf{Field-miss risk} is the
realized per-document fraction of gold fields missed---the quantity the
theorem bounds in expectation at $\alpha=0.10$; the remaining columns are
empirical, and a single-split realization may exceed $\alpha$. SpanCRC uses the mixed rule; fallback types inherit only the pooled bound.}
\label{tab:spancrc}
\end{table}

\subsection{A Diagnostic with an Explicit Null}
\label{sec:boundary_escape_results}

At familywise level $0.10$ (Fig.~\ref{fig:spancrc_main}(b)), the test of Section~\ref{sec:boundary_escape} rejects two of SROIE's \sroieNEligible{} eligible fields---\texttt{ADDRESS} (enrichment \sroieAddrEnr, Holm-adjusted $p=\sroieAddrHolm$) and \texttt{COMPANY} (\sroieCompEnr, $\sroieCompHolm$), both at the Monte-Carlo floor $p=1/(B{+}1)\approx2\times10^{-4}$---and none of the \cleanNEligible{} eligible field types on the clean datasets: $0$ of \cordNEligible{} eligible (of \cordNPresent{} present) on CORD, $0/\funsdNEligible$ of \funsdNPresent{} on FUNSD, $0/\wildreceiptNEligible$ of \wildreceiptNPresent{} on WildReceipt.

\textbf{Neither the procedure nor the family changes this.} Holm controls familywise error under the stated null with no assumption on how field statistics covary, and costs nothing here: Holm, BH and BY reject exactly $\{\texttt{ADDRESS}, \texttt{COMPANY}\}$ and nothing else, per dataset or over all \pooledNEligible{} eligible benchmark fields pooled (pooled Holm $\pooledAddrHolm$, BY $\pooledAddrBY$), on all three calibration splits. What Holm does \emph{not} do is weaken the within-field null; for that, the document-blocked intervals corroborate under weaker assumptions---$[\sroieAddrCIlo, \sroieAddrCIhi]$ and $[\sroieCompCIlo, \sroieCompCIhi]$, both excluding $1$ while assuming independence only across documents. Eligibility matters: most WildReceipt and several CORD fields have short or no informative spans, so they are untested, not clean (\suppsec{S5}). The rejections carry a mechanism---the modal prediction over \texttt{ADDRESS} escapes is \texttt{B-ADDRESS} at span edges, a one-token boundary offset---and the test passes its falsification: on repaired annotations enrichment falls to \sroierepAddrEnr{} (raw $p=\sroierepAddrP$, bootstrap interval $[\sroierepAddrCIlo, \sroierepAddrCIhi]$, spanning $1$) and nothing is rejected under any procedure on any split. Nor is the result edge-specific by construction: adding a pre-specified interior mask and correcting over all \maskFamilyTotal{} (field, mask) pairs still rejects exactly the two SROIE fields, under the edge mask only (\suppsec{S5}).

\textbf{Size and power under corruption.} The positive validation above sits in one defective dataset, so we also validate synthetically over the same probabilities. \emph{Size}: redrawing escape positions uniformly within each informative span over \nullReps{} replicates, the familywise rejection rate at level $0.10$ is \funsdSizeRateHOLM{} (FUNSD) and \wildreceiptSizeRateHOLM/\cordSizeRateHOLM{} (WildReceipt, CORD) under Holm, against \funsdSizeRateUncorr{} uncorrected---the multiplicity control is doing visible work. \emph{Power}: extending spans one token onto a following \texttt{O} token---the overreach the SROIE audit surfaced---then recomputing scores, threshold and test, a \emph{single} corrupted FUNSD \texttt{QUESTION} span is detected at rate \funsdQuestPowerTwo{} over \nCorruptSeeds{} seeds, rising to \funsdQuestPowerFive{} at two spans and \funsdQuestPowerFifty{} at \funsdQuestNCorrFifty. Short-span fields show the announced blind spot: corrupted one-token WildReceipt spans become two-token spans that are all edge, so power never exceeds \wildrecPowerMax; a start-side shift also corrupts an interior token, diluting its signature (power $\le \startShiftPowerMax$). One disclosure: FUNSD \texttt{QUESTION} carries a borderline positional signal on the \emph{clean} labels (raw $p=\funsdQuestP$, Holm $\funsdQuestHolm$---not a finding), and corrupting another field occasionally tips it over; events, dose grids, and seeds are in \suppsec{S5}.

\subsection{Is the Collapse Just Small Calibration Counts?}
\label{sec:conditional_baselines}

The credible objection to reading class-conditional coverage as a label-noise signal is that class-conditional CP is unreliable at small calibration counts. Three controls. A \emph{feasibility bound}: a class-conditional quantile exists only for $n \geq \lceil (1-\alpha)/\alpha \rceil - 1$ calibration tokens ($\cordFeasBound$ here); classes below it are marked, not scored. A \emph{matched-$n$ control}: subsampling a fixed cohort of well-populated clean CORD classes so only $n$ varies gives coverage \matchedNCovs{} at $n=5/10/20/50/100$---a nine-point cost at $n=5$, far from a collapse to zero. \emph{Stronger baselines}: with \cordNBelowFeas{} classes below the bound, clustered CP~\cite{ding2023clustered} degenerates toward marginal calibration ($\cordCovGapClustered$ vs \cordCovGapMarg{} pp CovGap); interpolation~\cite{ding2025longtailed} and full class-conditional calibration help ($\cordCovGapInterp$, $\cordCovGapMond$ pp), the latter at set size $\cordSizeMarg \to \cordSizeMond$. Conditional CP at this granularity is a trade, not a free repair---part of why we move the guarantee to spans.

\subsection{Comparison with Label-Error Detectors}
\label{sec:audit_baselines}

Under planted CORD label noise, with corrupted tokens known by construction, we compare against Cleanlab-token~\cite{wang2022tokenerrors}, AUM~\cite{pleiss2020aum}, cartography~\cite{swayamdipta2020cartography}, inductive-CP~\cite{zhan2025cleaning} and max-softmax. At token-level ranking our diagnostic is weaker, and we report that directly: area under the precision--recall curve (AUPRC) \leOursAuprcLo--\leOursAuprcHi{} over six noise conditions against \leCleanlabAuprcLo--\leCleanlabAuprcHi{} for Cleanlab and \leAumAuprcLo--\leAumAuprcHi{} for AUM---scoring a class-level statistic per token is the wrong use of it. At class level, under class-targeted noise it ranks that class $\leOursRankLo$th--$\leOursRankHi$th of $\leNClasses$ against $\leBaseRankLo$st--$\leBaseRankHi$th for the baselines, but never top-3, and under uniform or BIO-shift noise it ranks $\leOursRankUniform$th and $\leOursRankBioShift$th. Localization comes instead from the boundary-escape test, which conditions on position and carries a null (\suppsec{S7}).

\subsection{Repairing SROIE: Closing the Loop}
\label{sec:sroie_repair}

If the diagnostic localizes annotation defects, repairing what it points at should silence it. SROIE permits a direct test: the official Task-3 release ships ground-truth field \emph{strings} alongside the OCR, so token labels can be re-derived from scratch. The pre-registered gate---each field string matching a contiguous OCR token run exactly, up to whitespace and case, at $\ge 95\%$ per split---failed at \sroieGateTrainPct\% on train and \sroieGateTestPct\% on test (pooled \sroieAlignStrictPct\%), identically across three independent data lineages (public mirrors, a Kaggle re-download, the official competition site). The failure is a property of the annotations, not of a copy---why SROIE is a case study, not a benchmark. Nor is the residual irreducible OCR error: punctuation-insensitive matching recovers \sroieAlignPunctPct\% more and numeric normalization of \texttt{total} another \sroieAlignNumericPct\%, reaching \sroieAlignNumericCum\% under the \emph{relaxed} matchers; of the remainder, \sroieAlignNoncontigPct\% are non-contiguous (the multi-line address signature) and \sroieAlignUnmatchedPct\% admit no token subsequence at all (gold \texttt{81750} against OCR \texttt{B1750}). Failures concentrate on \texttt{address} (\sroieFieldAddressStrict\% exact on test, against \sroieFieldCompanyStrict--\sroieFieldTotalStrict\% elsewhere), whose multi-line strings are punctuated inconsistently against the OCR. We rebuilt the bundle under the relaxed matchers and re-ran the protocol as a separate lineage; the gate decision stands (per-field alignment rates and the repaired-lineage protocol are in \suppsec{S6}).

The outcome is worth reporting because it is mixed. Measured as the earlier literature would, the repair looks like a refutation: \texttt{B-ADDRESS} rises $\sroieBAddrCovStd \to \sroieBAddrCovRep$ but \texttt{I-ADDRESS} \emph{falls} $\sroieIAddrCovStd \to \sroieIAddrCovRep$, and marginal CovGap improves only $\sroieCovGapMarg \to \sroierepCovGapMarg$ pp. Measured on the objects this paper argues for, it is a clean confirmation: span coverage rises $\sroierepairedSpanCovTok \to \sroierepairedSpanCovFld$ (Table~\ref{tab:spancrc}), and the test that rejected \texttt{ADDRESS} at the Monte-Carlo floor now rejects nothing ($p=\sroierepAddrP$, enrichment \sroierepAddrEnr). A repair that redistributes token-level errors while removing the positional signature is what an alignment fix should look like; per-class token coverage cannot see the difference.

\subsection{Calibration, Robustness and Uncertainty Baselines}
\label{sec:uncertainty_baselines}

Three supporting analyses are in \suppsec{S8} and \suppsec{S9}. \emph{Calibration}: temperature-scaled expected calibration error (ECE) over three training seeds is $\cordECE \pm \cordECESd\%$ (CORD), $\wildreceiptECE \pm \wildreceiptECESd\%$ (WildReceipt), $\funsdECE \pm \funsdECESd\%$ (FUNSD); maximum calibration error (MCE) is an order of magnitude larger, driven by low-population bins~\cite{guo2017calibration}. \emph{Robustness}: under $9$ image perturbations at $3$ severities with thresholds held at clean values, mean F1 drop is $\robustFunsdFDrop$ pp on FUNSD and mean coverage drop below $0.15$ pp everywhere (worst cell $\robustWorstCovDrop$ pp); gold OCR is preserved~\cite{ohrbench2025}, and coverage here is empirical since perturbation breaks exchangeability. \emph{Baselines}: RAPS finds little room to shrink CORD's concentrated sets; MC Dropout~\cite{gal2016dropout} hurts (seed-42 CORD ECE $\cordEceSeed \to \cordMcEce\%$, coverage $\cordLacCovSeed \to \cordMcCov\%$) at $\cordMcPasses\times$ inference cost.

%------------------------------------------------------------------------
\section{Discussion and Limitations}
\label{sec:discussion}

\subsection{What the Diagnostic Caught, and What It Cannot}
\label{sec:cp_data_audit_discussion}

\textbf{A schema bug that aggregate metrics hid.} The span-level view arrived
by way of a bug in our own pipeline. An early CORD pipeline mapped gold
annotations onto a hardcoded BIO list spelling sub-menu fields with
underscores (\texttt{MENU.SUB\_NM}) where CORD~v2 uses dots, silently
relabeling $5.04\%$ of tokens ($1{,}204/23{,}909$) as background. Nothing in
the standard loop exposed it (the model reached a competitive,
now-invalidated micro-F1 of $95.92$); per-class conformal analysis did:
\texttt{O} sat near $79\%$ coverage against the $90\%$ every other class met,
and should not exist in CORD at all.

\textbf{What generalizes, and what does not.} A per-class coverage violation
under a clean protocol does not imply a labeling problem: on \emph{corrected}
CORD, \cordNZeroClasses{} of \cordNClasses{} classes still show $0\%$ marginal
coverage, and the dose-response records the same CovGap at zero injected noise
(Section~\ref{sec:conditional_baselines})---a raw deficit is a screening
signal, not evidence. What generalizes is pairing a span-level guarantee with
a diagnostic that has a null: with $\noiseFlipped$ corrupted tokens in
$\noiseTotalTokens$ cutting the affected class's coverage
$\noiseCovClean \to \noiseCovDirty\%$ while test F1 \emph{rises}, the
defensible claim is not ``conformal prediction detects label noise'' but that
token-level marginal coverage is blind to defects that span-level,
position-conditioned diagnostics expose.

\subsection{Reading \texorpdfstring{$\alpha$}{alpha}, and Consuming the Sets}
\label{sec:alpha_operational}

$\alpha=0.10$ bounds the \emph{expected} per-document fraction of missed gold fields: an average over documents, not a promise that each misses at most $10\%$ of its fields or that each field type is covered at $90\%$. Concretely, SROIE receipts carry \sroieSpansPerDoc{} required fields each, so the bound reads ``at most $0.4$ expected missed fields per receipt''---guaranteed for no receipt individually. Choosing $\alpha$ is then a costing exercise (expected review burden $\approx \alpha \times$ fields per document $\times$ volume, against the cost of a miss); per-field or adaptive $\alpha$ would need a guarantee we do not have.

What a set-size increase means also depends on its shape, which averages hide (\suppsec{S8}). CORD's $\cordSizeMult\times$ inflation is a uniform tax---$\cordOpMulti\%$ of tokens carry multi-label sets (p90 size \cordOpPninety)---so essentially every field arrives with alternatives and consumption is triage---rank candidates, apply format rules, or route to review; \methodname{} decodes no BIO-consistent alternatives. SROIE and WildReceipt sets stay near-singleton ($\sroieOpSingleton\%$, $\wildreceiptOpSingleton\%$); there the practical cost is empty sets ($\wildreceiptOpEmpty\%$ of WildReceipt tokens), forced abstentions a pipeline must route somewhere.

\subsection{Implications for Evaluation Practice}

Three reporting practices follow. First, the coverage unit should match the
delivered object: for field-span output, token-marginal or first-token
coverage is a proxy to be accompanied by field-miss risk or full-span
coverage. Second, formal and
empirical quantities should be separated: the CRC statement concerns expected
per-document field-miss risk, while full-span coverage and CovGap summarize
the realized split. Third, audit claims should carry their testability
conditions---eligible field types, informative-span counts, multiplicity
correction, and the assumption behind each raw $p$-value (\suppsec{S5}).

The same discipline applies upstream: derive label schemas from the data
rather than through permissive fallbacks, isolate calibration documents from
training and temperature fitting, and evaluate repairs as a separate lineage
rather than using them to rewrite a failed quality gate (\suppsec{S1}).

%------------------------------------------------------------------------
\section{Conclusion}
\label{sec:conclusion}

Token-level marginal coverage can be nominal while the complete fields an extractor delivers remain unreliable. \methodname{} makes the complete field the evaluation unit: conformal risk control bounds expected per-document field-miss risk, and the same calibrated threshold drives a position-conditioned boundary-escape audit. On SROIE this repairs the proxy failure without retraining and localizes the annotation defect behind it---which an independent re-alignment confirms and a repair silences. Report reliability for the object actually delivered, and audit the annotations when proxy-level coverage and field-level behavior disagree.

Limitations: \textbf{First}, the guarantee is a risk, not a coverage: SpanCRC bounds the \emph{expected} missed-field fraction per document, not the probability a given span is covered, so one split's realized risk may exceed $\alpha$. \textbf{Second}, field-conditional calibration is support-limited: fields with fewer than $m_0=\mzero$ calibration spans fall back to the pooled threshold, as most CORD fields do, so span CovGap improves only $\cordCovGapTok \to \cordCovGapFld$ pp at $\cordSizeMult\times$ the set size; level-calibrated interpolation removes that cost under the pooled bound only (Section~\ref{sec:spancrc_results}). \textbf{Third}, the audit needs multi-token spans: two tokens or fewer carry no positional information, leaving short-span schemas such as WildReceipt largely untestable. \textbf{Fourth}, real-data validation rests on one positive: \texttt{ADDRESS} and \texttt{COMPANY} share the same SROIE receipts, and cross-span independence is the strongest null assumption. \textbf{Fifth}, scope is four English receipt and form corpora and one backbone family; multilingual and long-document settings are untested.

A \emph{field-conditional} guarantee for the level-calibrated interpolated estimator, plausibly via group-conditional constructions~\cite{gibbs2025conditional, bairaktari2025kandinsky}, would carry the method to schemas like CORD and yield the per-field $\alpha$ Section~\ref{sec:alpha_operational} leaves open; the short-span blind spot belongs to the position family rather than the test, so another pre-specified mask may recover power on two-token fields; and evidence resting on one defective corpus would be strengthened by more corpora with independently verifiable annotations.

\paragraph{Acknowledgment.}
This work was supported by the Natural Sciences and Engineering Research Council of Canada (NSERC) through the Discovery Grant Program under Grant \mbox{RGPIN-2025-05449}.

%------------------------------------------------------------------------
{\small
\bibliographystyle{ieeenat_fullname}
\bibliography{calidoc}
}

\end{document}